%% file: main.tex
\documentclass[10pt,twocolumn,letterpaper]{article}

\usepackage[pagenumbers]{cvpr} 
\usepackage{etoolbox}
\makeatletter
\patchcmd{\@maketitle}
  {\vskip .375in}
  {\vskip .05in}
  {}
  {\PackageWarning{my-paper}{Could not adjust CVPR title spacing}}
\makeatother


\usepackage[T1]{fontenc}
\usepackage{lmodern}
\usepackage{microtype}
\usepackage{amsmath,amssymb,amsfonts,amsthm,mathtools,bm,braket}
\usepackage{graphicx,booktabs,tabularx,array,multirow}
\usepackage{algorithm}
\usepackage{algpseudocode}
\usepackage[numbers,sort&compress]{natbib}
\usepackage[dvipsnames]{xcolor}
\usepackage{enumitem}
\usepackage{tikz}
\usetikzlibrary{arrows.meta,positioning,calc}
\usepackage{balance}
\setlist[itemize]{leftmargin=*,topsep=2pt,itemsep=2pt}
\setlist[enumerate]{leftmargin=*,topsep=2pt,itemsep=2pt}

\definecolor{navy}{RGB}{22,48,84}
\definecolor{teal}{RGB}{10,122,137}
\definecolor{circuitblue}{RGB}{222,239,247}
\definecolor{circuitgreen}{RGB}{220,241,226}
\definecolor{circuitorange}{RGB}{255,240,222}

\newtheorem{theorem}{Theorem}
\newtheorem{proposition}{Proposition}

\newtheorem{lemma}{Lemma}
\theoremstyle{definition}
\newtheorem{definition}{Definition}

\theoremstyle{remark}

\usepackage{amsmath}
\usepackage{mathrsfs}

\usepackage{tikz}
\usepackage{quantikz}

\usepackage{graphicx}
\usepackage{wrapfig}

\definecolor{cvprblue}{rgb}{0.21,0.49,0.74}
\usepackage[pagebackref,breaklinks,colorlinks,allcolors=cvprblue]{hyperref}

\def\confName{CVPR}
\def\confYear{2027}

\title{Distributionally Robust Quantum Kernel Learning under \\ Finite-Shot Measurements}

\author{Duong The Do\\
Arizona State University\\
Tempe, AZ 85281, USA\\
{\tt\small duongdo@asu.edu}
\and
Duong Tung Nguyen\\
Arizona State University\\
Tempe, AZ 85281, USA\\
{\tt\small duongnt@asu.edu}
}

\begin{document}
\maketitle
\input{Sections/Sec0}    
\input{Sections/Sec1}

\input{Sections/Sec2}

\input{Sections/Sec3}
\input{Sections/Sec4}

\input{Sections/Sec5}

\input{Sections/Sec6}

{
    \small
    \bibliographystyle{ieeenat_fullname}
    \bibliography{main}
}






\end{document}

%% file: Sections/Sec0.tex
\begin{abstract} 
    Robust visual recognition under distribution shift remains challenging, particularly when learning relies on quantum kernels whose acquisition is computationally expensive and subject to finite-shot measurement uncertainty. We introduce \emph{Distributionally Robust Quantum Kernel Learning} (DRQKL), a framework integrating quantum fidelity kernels, positive-semidefinite (PSD)-stabilized Nystr\"om approximation, and Pearson $\chi^2$-distributionally robust support vector machines (SVMs). The resulting classifier admits an exact convex conic formulation, while the low-rank construction reduces the number of distinct training fidelity queries from $\Theta(n^2)$ to $O(nm)$ for $m\ll n$ landmarks. We establish an ambiguity-radius-dependent stability bound in the centered kernel spectral norm and characterize landmark approximation through the Hilbert--Schmidt geometry of quantum states. Building on these results, we derive high-probability finite-shot and end-to-end guarantees that explicitly separate landmark approximation, ridge regularization bias, quantum measurement uncertainty, and numerical optimization error. We investigate the robustness--measurement trade-off across four binary visual recognition benchmarks, including breast-ultrasound and chest-radiograph classification, under controlled subpopulation mixture shifts. Our analysis provides a principled connection between distributional robustness, quantum-kernel geometry, and measurement efficiency, with guarantees on the robust training objective rather than arbitrary out-of-distribution generalization. 
\end{abstract}

%% file: Sections/Sec1.tex
\section{Introduction}
\label{sec:intro}

Reliable visual recognition remains challenging under distribution
shifts, particularly in medical imaging, where changes in patient
populations, imaging protocols, and acquisition environments can
degrade predictive performance \citep{zech2018,koh2021wilds}.
Empirical risk minimization (ERM) may underemphasize difficult or
underrepresented subpopulations \citep{hashimoto2018,sagawa2020}.
Distributionally robust optimization (DRO) addresses uncertainty
in empirical sample weights by minimizing worst-case risk over a
prescribed ambiguity set \citep{namkoongduchi2016,duchinamkoong2019}.
However, when learning relies on an approximated or measured
kernel, errors in the similarity representation introduce another
source of uncertainty into robust learning.

Quantum kernel methods construct nonlinear similarities through
quantum-state embeddings \citep{schuldkilloran2019,havlicek2019}.
For a fixed $q$-qubit encoding $U_\phi(x)$, the fidelity kernel is
$k_Q(x,x')=|\langle 0^q|U_\phi^\dagger(x)U_\phi(x')|0^q\rangle|^2
=\operatorname{Tr}(R_xR_{x'})$, where
$R_x=|\phi(x)\rangle\langle\phi(x)|$.
This Hilbert--Schmidt representation establishes positive
semidefiniteness (PSD) by construction and permits convex
downstream kernel classification with a fixed feature map,
without implying predictive advantages over classical
kernels \citep{huang2021,kubler2021}.

\textbf{Measurement and robustness challenges.}
Constructing a full quantum kernel for $n$ samples requires
$\Theta(n^2)$ fidelity queries, or $\Theta(n^2S)$ circuit
executions with $S$ shots per query. Under ideal independent
measurements, each fidelity estimate has variance at most
$1/(4S)$, while the estimated Gram matrix need not be PSD.
Quantum-kernel concentration can further increase measurement
requirements \citep{gentinetta2024,thanasilp2024}.
Nystr\"om approximation reduces acquisition to
$\mathcal O(nm)$ queries using $m\ll n$ landmarks
\citep{gittensmahoney2016,musco2017}.
Recent quantum-kernel methods investigate low-rank and
measurement-efficient acquisition
\citep{coelho2025qekta,germain2026reduced,
xu2026aqka,do2026icaqkl}.
Yet finite-shot errors perturb both sample-to-landmark
similarities and the landmark Gram matrix, whose spectral
inversion can amplify errors. PSD correction ensures a valid
surrogate kernel, while ridge regularization limits
amplification at the cost of approximation bias.

These difficulties interact with DRO: adversarial sample
reweighting changes how kernel perturbations affect the robust
learning objective. We consider the empirical Pearson $\chi^2$
ambiguity set
$\mathcal U_{\chi^2,n}(\rho)=
\{p\in\Delta_n:\frac{n}{2}\|p-\mathbf1/n\|_2^2\le\rho\}$,
where $\rho\ge0$ controls departures from uniform weights and
$\rho=0$ recovers ERM. This set reweights observed training
samples rather than arbitrary unseen distributions.
Our central question is:
\emph{How does the robustness radius affect sensitivity to
quantum-kernel errors, and how can approximation, measurement,
and optimization errors be controlled jointly?}

We develop \emph{Distributionally Robust Quantum Kernel Learning}
(DRQKL), combining finite-shot, PSD-stabilized Nystr\"om features
with Pearson $\chi^2$-robust SVMs.
For fixed quantum encodings, DRQKL admits an exact convex conic
formulation, separating quantum-kernel acquisition from
classical robust optimization.

\textbf{Radius-aware stability.}
Using the robust SVM dual, we exploit the Pearson ambiguity-set
geometry and the label-balance constraint induced by the
unregularized intercept. For the optimal robust training value
$V_\rho(K)$, we establish
\begin{equation}
\label{eq:intro_radius_stability}
|V_\rho(K)-V_\rho(K')|
\le L_\rho^{\mathrm{bal}}
\|H_n(K-K')H_n\|_2,
\end{equation}
where $H_n\!=\!I_n\!-\!\mathbf1\mathbf1^\top/n$ and
$L_\rho^{\!\mathrm{bal}}\!=\!
\frac{C^2}{2\lambda_0}\min\{(1\!+\!2\rho)/n,1/2\}$,
with $C,\lambda_0\!>\!0$ denoting the hinge-risk and quadratic
regularization coefficients. Label balance makes the
robust training value insensitive to kernel perturbations
eliminated by centering, yielding a sharper bound whose
sensitivity coefficient increases with $\rho$ before
saturating. This characterizes worst-case kernel-error
sensitivity, not actual prediction error.


\textbf{Quantum geometry and finite-shot guarantees.}
We interpret Nystr\"om approximation as projection of
quantum-state operators in Hilbert--Schmidt space,
establishing PSD ordering, a centered landmark residual
bound, and a one-sided comparison of robust training values.
To handle measurement uncertainty, we derive complementary
Gram-based and feature-based perturbation bounds that
account for errors in both kernel blocks. Combining these
results yields a high-probability signed guarantee separating
landmark approximation, ridge bias, finite-shot uncertainty,
and certified numerical optimization error. For fixed
problem parameters, the finite-shot contribution admits an
$\mathcal O(S^{-1/2})$ upper-bound rate, up to logarithmic factors.

We evaluate DRQKL on four binary visual recognition benchmarks,
including breast-ultrasound and chest-radiograph classification.
Under controlled subpopulation mixture shifts, DRQKL improves
shifted AUROC by an average of $0.0195$ and worst-group accuracy
by $3.3$ percentage points over matched quantum ERM.
For $n\!=\!2000$ and $m\!=\!64$, Nystr\"om acquisition reduces distinct
training fidelity queries by $93.7\%$ relative to full-kernel
construction. We also examine ambiguity-radius sensitivity
and finite-shot objective stability.

\noindent\textbf{Our main contributions are:}
\begin{itemize}[itemsep=1pt, topsep=2pt, parsep=0pt, partopsep=0pt]
\item \textbf{Radius-aware robust kernel stability.}
We derive a bias-aware dual characterization and a
centered spectral stability bound that explicitly links the
Pearson $\chi^2$ ambiguity radius to kernel-error sensitivity.

\item \textbf{Quantum landmark geometry and finite-shot analysis.}
We establish PSD ordering and quantum-state projection bounds
for Nystr\"om approximation, together with high-probability
Gram-based and feature-based bounds for finite-shot kernel errors.

\item \textbf{End-to-end guarantees and visual validation.}
We combine approximation, ridge, measurement, and optimization
errors into a signed robust training-value certificate and
evaluate robustness and measurement efficiency across four
visual recognition benchmarks.
\end{itemize}

The guarantees concern the empirical robust training objective,
not arbitrary distribution-shift generalization or quantum
computational advantage.

%% file: Sections/Sec2.tex
\section{Related Work}
\label{sec:related}

\noindent\textbf{Robust Visual Learning under Distribution Shift.}
Group DRO minimizes worst-group loss over predefined
subpopulations, with generalization depending on
regularization and model selection \citep{sagawa2020}.
WILDS benchmarks naturally occurring distribution shifts
\citep{koh2021wilds}, while invariant learning seeks
representations stable across environments
\citep{kim2025sil}. In contrast, we use empirical
Pearson $\chi^2$-DRO to adversarially reweight training
examples without requiring group labels. This models
uncertainty in empirical sample weights rather than
arbitrary support-changing shifts.

\noindent\textbf{Distributionally Robust Kernel Classification.}
Empirical $f$-divergence DRO provides tractable approaches
to worst-case risk minimization
\citep{namkoongduchi2016,duchinamkoong2019,levy2020}.
Existing kernel formulations consider RKHS-defined
ambiguity sets \citep{zhu2021kerneldro} and moment-based
robust chance-constrained SVMs \citep{lin2024drcks}.
Rather than introducing a new ambiguity model or convex
reformulation, we characterize how the Pearson $\chi^2$
ambiguity radius affects the sensitivity of the optimal
robust SVM training value to kernel perturbations.

\noindent\textbf{Quantum Kernels, Approximation, and Stability.}
QKL depends on feature encoding and
measurement resources
\citep{schuldkilloran2019,havlicek2019,huang2021,kubler2021},
while kernel concentration and finite-shot uncertainty
introduce additional challenges
\citep{thanasilp2024,gentinetta2024}.
Nystr\"om approximation provides low-rank kernel
guarantees \citep{gittensmahoney2016,musco2017},
with quantum applications in measurement-efficient
acquisition \citep{coelho2025qekta,germain2026reduced}.
AQKA investigates shot-budget allocation, while ICAQKL
develops adaptive low-rank acquisition and finite-shot
QSVM guarantees \citep{xu2026aqka,do2026icaqkl}.
Classical and quantum kernel perturbation analyses
further characterize downstream learning and prediction
sensitivity \citep{cortesmohri2010,govender2026crosskernel}.
Our work instead establishes ambiguity-radius-dependent
stability in the centered kernel spectral norm and
combines it with quantum landmark geometry and finite-shot
bounds. The resulting end-to-end guarantee separates
landmark approximation, ridge bias, measurement uncertainty,
and optimization error in the robust training objective.

%% file: Sections/Sec3.tex
\section{Methodology}
\label{sec:drqkl}
\begin{figure*}[t] 
    \centering 
        \includegraphics[width=0.75\textwidth]{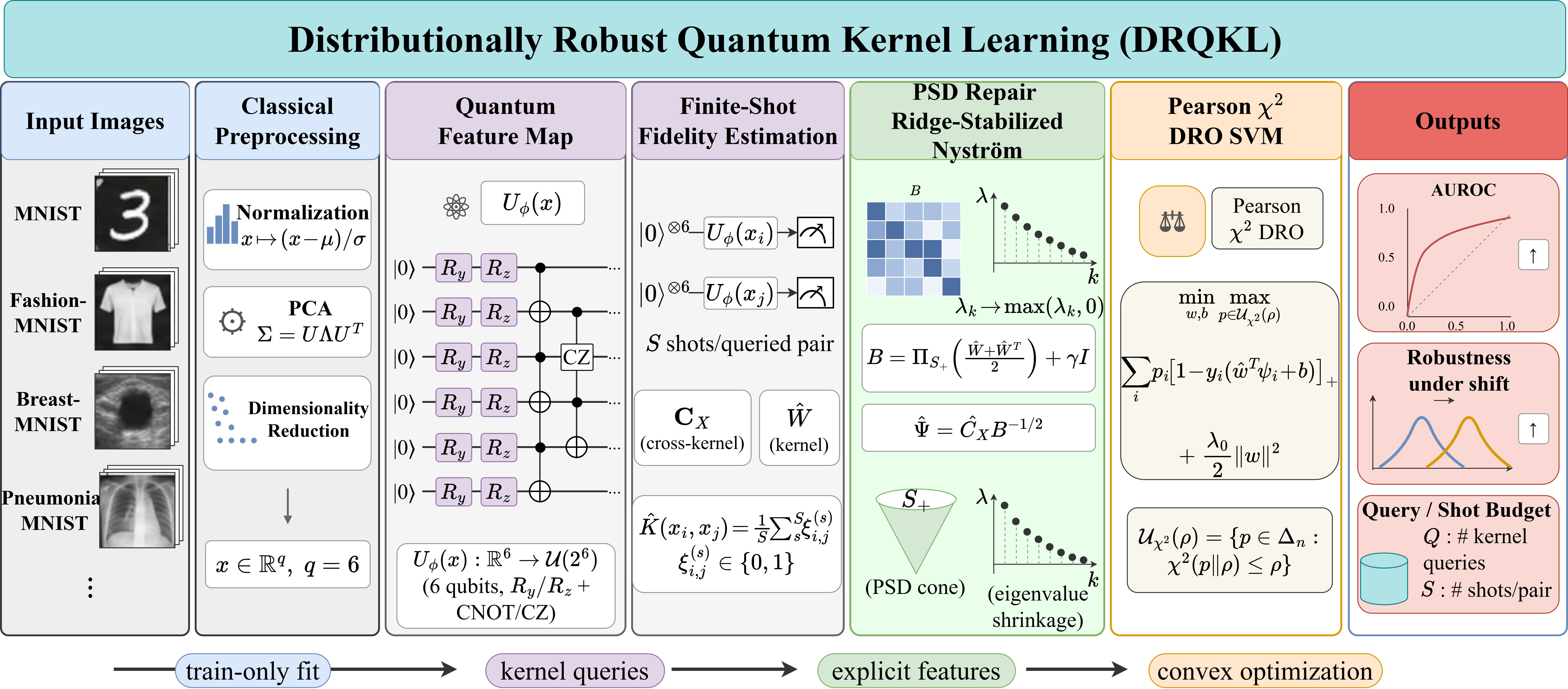} 
        \caption{ \textbf{Architecture of DRQKL.} Visual inputs are encoded using a fixed quantum feature map. Finite-shot fidelity measurements construct landmark kernel blocks, which are transformed into PSD-stabilized Nystr\"om features. A convex Pearson $\chi^2$-robust SVM learns the classifier using the resulting low-dimensional representation. } 
    \label{fig:drqkl-architecture} 
    \end{figure*}

    We introduce \emph{Distributionally Robust Quantum Kernel Learning} (DRQKL), a hybrid quantum--classical framework combining finite-shot quantum fidelity kernels, PSD-stabilized Nystr\"om approximation, and Pearson $\chi^2$-distributionally robust SVMs. As shown in \cref{fig:drqkl-architecture}, the framework constructs explicit low-dimensional quantum-kernel features and optimizes a convex robust classification objective. The effects of approximation and measurement uncertainty are analyzed in \cref{sec:theory}.

\subsection{Quantum Feature Maps}
\label{sec:visualpipeline}
    Given a binary visual classification dataset $\mathcal D_n=\{(I_i,y_i)\}_{i=1}^n$, a classical representation map $a$ produces circuit inputs $x_i=a(I_i)\in\mathbb R^q$. We use train-fitted normalization and PCA, followed by bounded rescaling to circuit-angle coordinates. An alternative configuration uses a frozen visual encoder followed by train-fitted projection to $q$ dimensions. All data-dependent preprocessing is fitted on the training partition only.

    \begin{figure}[h]
        \centering
        \includegraphics[width=0.85\columnwidth]{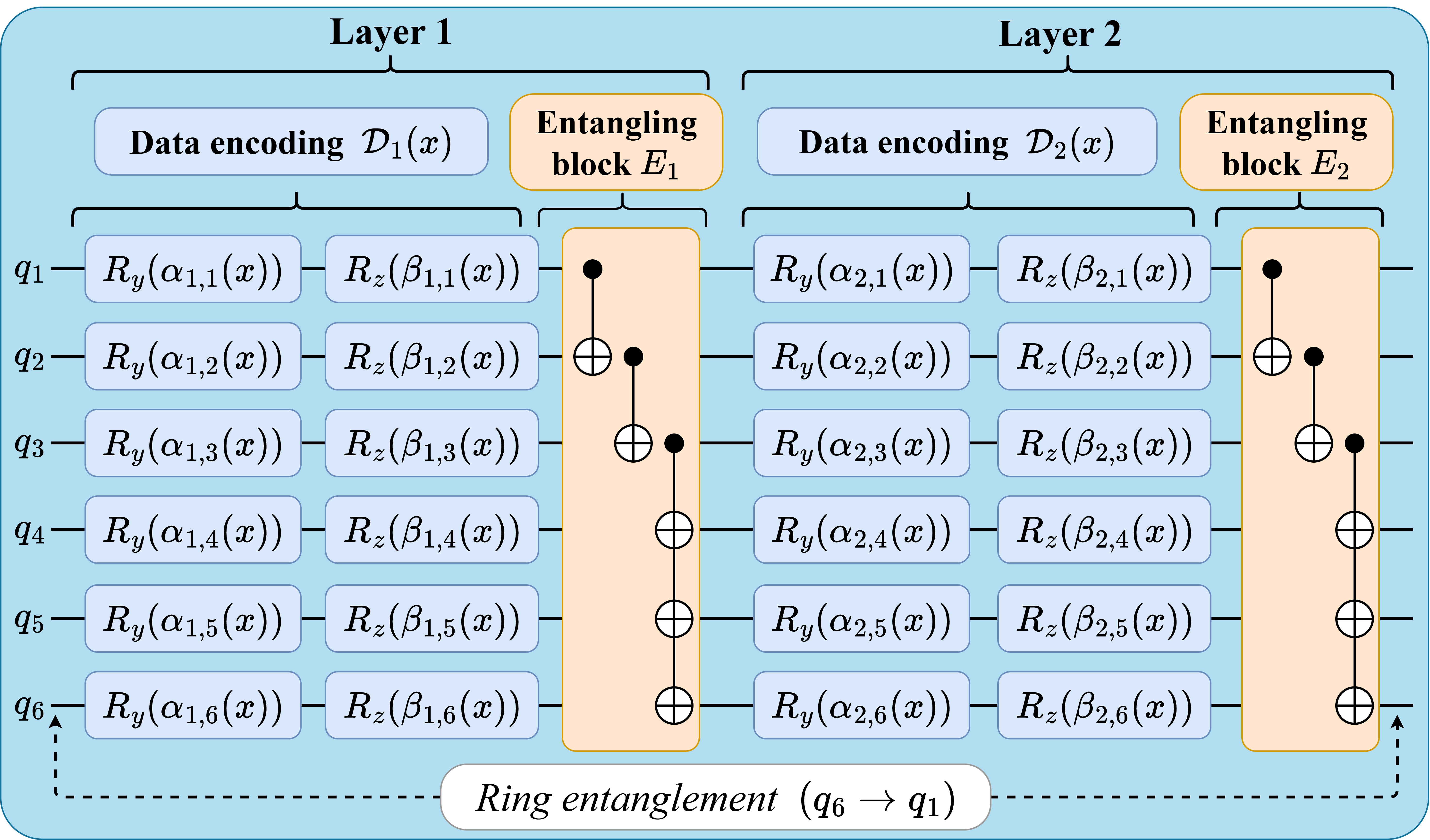}
        \caption{ \textbf{Quantum feature-map circuit.} }
        \label{fig:qfeaturemap}
    \end{figure}

    A fixed $q$-qubit feature map prepares $|\phi(x)\rangle = U_\phi(x)|0\rangle^{\otimes q}$.
    Our architecture uses $q=6$ qubits and $L=2$ data-reuploading layers, as illustrated in \cref{fig:qfeaturemap}. The encoding is defined by 
    \begin{equation} 
    \label{eq:layeredcircuit} 
        U_\phi(x) = U_L(x)\cdots U_1(x), \quad U_\ell(x)=E_\ell V_\ell D_\ell(x), 
    \end{equation}
    where $D_\ell(x)$ applies data-dependent rotations, $V_\ell$ contains fixed single-qubit processing gates, and $E_\ell$ denotes an entangling block. The encoding operator is 
    \begin{equation} 
    \label{eq:dataencoding} 
        D_\ell(x) = \bigotimes\nolimits_{j=1}^{q} R_z \big(\beta_{\ell j}(x)\big) R_y \big(\alpha_{\ell j}(x) \big), 
    \end{equation} 
    where $R_\nu(t)=\exp(-it\sigma_\nu/2)$ and the rotation angles are prescribed functions of the input.

    The quantum circuit and its parameters remain fixed throughout kernel acquisition and classifier optimization. Consequently, DRQKL optimizes the downstream robust SVM without jointly training the quantum feature map. The resulting state embedding defines the quantum fidelity kernel used in the stabilized Nystr\"om construction described next.

\subsection{Finite-Shot Nystr\"om Quantum Kernels}
\label{sec:quantumnystrom}

\noindent \textbf{Quantum fidelity estimation.}
    The fixed feature map induces the fidelity kernel \begin{equation} \label{eq:qkernel} k_Q(x,z) =|\langle\phi(x)|\phi(z)\rangle|^2 =\operatorname{Tr}(R_xR_z), \end{equation} where $R_x=|\phi(x)\rangle\langle\phi(x)|$. The corresponding Gram matrix $K_Q=[k_Q(x_i,x_j)]_{i,j=1}^n$ is PSD under the Hilbert--Schmidt inner product. 
    
    Each fidelity is estimated by applying $U_\phi^\dagger(z)U_\phi(x)$ to $|0\rangle^{\otimes q}$ and measuring the all-zero outcome. Under ideal, independent measurements, $\widehat k_Q(x,z) =\frac{1}{S} \sum\nolimits_{s=1}^{S}\xi_s(x,z)$ and $\operatorname{Var}[\widehat k_Q(x,z)] =\frac{k_Q(x,z)(1-k_Q(x,z))}{S} \le\frac{1}{4S}$
    where $\xi_s(x,z)\overset{\mathrm{i.i.d.}}{\sim} \operatorname{Bernoulli}(k_Q(x,z))$. The estimator is unbiased, but independently estimated kernel entries need not form a PSD Gram matrix.

\noindent \textbf{Stabilized Nystr\"om features.}
    Let $Z=\{z_j\}_{j=1}^m$ denote $m\ll n$ distinct training landmarks, selected before the analyzed measurements. Define the landmark Gram matrix and sample-to-landmark block as 
    \begin{equation} 
    \label{eq:blocks} 
        W \!=\! [k_Q(z_j,z_k)]_{j,k=1}^m, \; C_X \!=\! [k_Q(x_i,z_j)]_{i,j} \!\in\! \mathbb R^{n\times m}. 
    \end{equation} 
    Here $W \!\in\! \mathbb R^{m\times m}$. For $\gamma \!>\! 0$, the ridge-regularized feature map is $\psi_\gamma(x) =(W+\gamma I_m)^{-1/2}k_Z(x)$ 
    where $k_Z(x)\!=\![k_Q(x,z_j)]_{j=1}^m \!\in\! \mathbb R^m$. The resulting feature matrix and kernel are $\Psi \!=\! C_X(W\!+\!\gamma I_m)^{-1/2}$ and $K_\gamma \!=\! \Psi\Psi^\top \!=\! C_X(W\!+\!\gamma I_m)^{-1}C_X^\top$.
    For the exact PSD kernel blocks, $K_\gamma$ converges as $\gamma \downarrow 0$ to the Nystr\"om surrogate $K_{\mathrm{Nys}} \!=\! C_X W^\dagger C_X^\top$.

    Finite-shot estimates $\widehat C_X$ and $\widehat W$ introduce perturbations into both blocks. To obtain a PSD-stabilized representation, we symmetrize and project the estimated landmark matrix onto the PSD cone, $\overline W = \Pi_{\mathbb S_+^m} \Big( \frac{\widehat W + \widehat W^\top}{2} \Big)$, $B = \overline W + \gamma I_m$, $\widehat\Psi =\widehat C_XB^{-1/2}$ and $\widehat K_\gamma = \widehat \Psi \widehat\Psi^\top \succeq 0$. 
    Since $B \!\succeq\! \gamma I_m$, $\|B^{-1}\|_2 \!\le\! \gamma^{-1}$. Thus, ridge regularization limits inverse-operator amplification, while introducing approximation bias. The resulting trade-off is characterized in \cref{sec:theory}.

\noindent\textbf{Quantum acquisition complexity.}
    For landmarks drawn from the training set, diagonal fidelities equal one and symmetric entries are measured once and reused. The number of distinct nontrivial fidelity queries is $N_{\mathrm{Nys}} \!=\! m(n\!-\!m) \!+\! \frac{m(m\!-\!1)}{2} \!=\! nm \!-\! \frac{m(m\!+\!1)}{2}$.
    Consequently, the acquisition complexity is $O(nm)$ queries, compared with $\Theta(n^2)$ for the full kernel. With $S$ shots per query, DRQKL requires $S N_{\mathrm{Nys}}$ circuit executions under uniform shot allocation. This count excludes landmark selection, test-time fidelities, classical computation, and hardware-dependent overhead.

\subsection{DR Large-Margin Classification}
\label{sec:robustlearning}

Let $\widehat\psi_i\in\mathbb R^m$ denote the Nystr\"om
features of $(x_i,y_i)$. For $w\in\mathbb R^m$ and an
unregularized intercept $b\in\mathbb R$, define
$\ell_i(w,b)=[1-y_i(w^\top\widehat\psi_i+b)]_+$.
The empirical-risk SVM solves
\begin{equation}
\label{eq:erm}
\min_{w,b}\;
\frac{\lambda_0}{2}\|w\|_2^2+
\frac{C}{n}\sum_{i=1}^n\ell_i(w,b),
\end{equation}
where $\lambda_0,C>0$.

\noindent Let $\Delta_n \!=\! \{p \!\in\! \mathbb R_+^n \!:\! \mathbf1^\top p\!=\!1\}$ and consider empirical reweightings within Pearson $\chi^2$ ambiguity set \citep{namkoongduchi2016,duchinamkoong2019}.

\begin{definition}[Empirical Pearson $\chi^2$ ambiguity set]
    \label{def:ambiguity}
        For $\rho\ge0$, define
        \begin{equation}
        \label{eq:chi2}
            \mathcal U_{\chi^2,n}(\rho)
            =\Big\{p\in\Delta_n:
            \frac{n}{2}\Big\|p-\frac{\mathbf1}{n}\Big\|_2^2
            \le\rho\Big\}.
        \end{equation}
    \end{definition}
    
DRQKL replaces empirical risk with worst-case
expected hinge loss  over this ambiguity set:
\begin{equation}
\label{eq:primal}
\min_{w,b}\;
\frac{\lambda_0}{2}\|w\|_2^2+
C\max_{p\in\mathcal U_{\chi^2,n}(\rho)}
\sum_{i=1}^n p_i\ell_i(w,b).
\end{equation}
The radius $\rho$ controls adversarial reweighting:
$\rho=0$ recovers \cref{eq:erm}, while
$\rho\ge(n-1)/2$ includes all simplex vertices
and yields the maximum individual hinge loss.
For fixed Nystr\"om features, \cref{eq:primal}
is convex in $(w,b)$ as a maximum of nonnegatively
weighted convex losses. The unregularized intercept
induces $y^\top\alpha=0$ in the dual, enabling
the centered kernel stability bound in \cref{sec:theory}.

\subsection{Exact Convex Reformulation}
\label{sec:exactadversary}

For $\rho>0$, $f$-divergence duality gives the exact
worst-case empirical risk
\begin{align}
    \label{eq:chi2perspective}
        \!\!\!\mathcal R_{\!\chi^2,\rho}(\ell)
        \!=\! \inf_{\substack{\eta \in \mathbb R\\ \tau \ge 0}} \!
        \Big\{\eta \!+\! \tau\Big(\rho \!-\! \frac12\Big) \!+\! \frac{1}{2n\tau}\! \sum_{i=1}^n [\tau \!+\! \ell_i \!-\! \eta]_+^2 \Big\}.\!\!
    \end{align}
where the quadratic-over-linear term uses its
closed perspective at $\tau=0$. Unlike the
mean--variance form, this representation remains
exact when simplex nonnegativity constraints
are active.

\begin{proposition}[Exact conic reformulation]
\label{prop:socp}
For $\rho>0$ and fixed Nystr\"om features,
\cref{eq:primal} is equivalent to
\begin{align}
\label{eq:socp}
\min_{w,b,t,d,\eta,\tau,v}\quad
&\frac{\lambda_0}{2}\|w\|_2^2
+C\left[\eta+\tau\left(\rho-\frac12\right)+v\right]\\
\text{s.t.}\quad
&t_i\ge1-y_i(w^\top\widehat\psi_i+b),\quad t_i\ge0,\nonumber\\
&d_i\ge\tau+t_i-\eta,\quad d_i\ge0,\quad i\in[n],\nonumber\\
&\|d\|_2^2\le2n\tau v,\quad \tau,v\ge0.\nonumber
\end{align}
All sample-indexed constraints hold for $i$; 
the quadratic constraint is rotated-second-order-cone
representable.
\end{proposition}

The convex program can be solved globally up to
numerical accuracy. A certified optimization gap
$\varepsilon_{\mathrm{opt}}$ requires primal- and
dual-feasible objective bounds, independently of
kernel approximation and measurement uncertainty.
For a test image $I$, the decision score is
$\widehat g(I)=\widehat w^\top B^{-1/2}
\widehat k_Z(a(I))+\widehat b$,
where $\widehat k_Z$ contains test-to-landmark
fidelity estimates. Test-time measurement uncertainty
is separate from the training-value guarantees
in \cref{sec:theory}.

%% file: Sections/Sec4.tex
\section{Theoretical Analysis}
\label{sec:theory}
 
We analyze the effects of low-rank approximation and
finite-shot measurements on DRQKL's optimal robust
training value using Pearson $\chi^2$-robust SVM
duality, quantum landmark geometry, and finite-shot
concentration. The training sample, quantum feature
map, and landmarks are fixed before measurement.
Our guarantees concern the regularized training
value, not population generalization.


\subsection{Robust Duality and Kernel Stability}
\label{sec:theory-dual}
    For a PSD kernel $K\in\mathbb S_+^n$, let $\varphi_i^{(K)}$ denote a corresponding feature realization and define 
    \begin{equation} 
    \label{eq:theory-V} 
        V_{\!\rho}(K) \!:=\! \min_{w,b} \! \Big\{\! \frac{\lambda_0}{2}\|w\|^2 \!+\! C \!\!\!\!\max_{p\in\mathcal U_{\chi^2\!,n}(\rho)} \!\sum_{i=1}^n p_i \ell_i^K(w,b) \!\Big\}, \!
    \end{equation} 
    where $\ell_i^K(w,b) =[1-y_i(\langle w,\varphi_i^{(K)}\rangle+b)]_+$. The optimal value depends on the Gram matrix rather than its particular feature realization.
    Let $Y \!=\! \operatorname{diag}(y_1, \ldots,y_n)$ and define the kernel-independent feasible set $ \mathcal A_\rho \!=\! \big\{\alpha \!\in\! \mathbb R_+^n: y^\top\alpha \!=\! 0, \exists p \!\in\! \mathcal U_{\chi^2,n}(\rho), \alpha_i \!\le\! Cp_i, \forall i \in[n] \big\}$.
    
    \begin{lemma}[Robust SVM duality]
    \label{lem:robust-svm-dual}
        For every $K\in\mathbb S_+^n$, $V_\rho(K) \!=\! \max_{\alpha\in\mathcal A_\rho} \! \big\{ \mathbf1^\top\alpha \!-\! \frac{\alpha^\top YKY\alpha}{2\lambda_0} \big\}$. The maximum is attained, and every feasible $\alpha$ satisfies $\|\alpha\|_2^2 \le C^2 b_\rho$, $b_\rho= \min\left\{ \frac{1+2\rho}{n},\frac12 \right\}$.
    \end{lemma}

    For the ideal fidelity kernel, let $R_i=|\phi(x_i)\rangle\langle\phi(x_i)|$ and $M_\alpha=\sum_i\alpha_i y_iR_i$. Then $\alpha^\top YK_QY\alpha =\operatorname{Tr}(M_\alpha^2)$, and $\operatorname{Tr}(M_\alpha)=0$. Let $\bar R=n^{-1}\sum_iR_i$ and $H_n=I_n-\mathbf1\mathbf1^\top/n$, we also have $(H_nK_QH_n)_{ij} =\langle R_i-\bar R,R_j-\bar R\rangle_{\mathrm{HS}}$ and $\operatorname{rank}(H_nK_QH_n) \le\min\{n-1,4^q-1\}$. 
    Thus, the centered fidelity kernel admits a realization in the traceless Hermitian operator subspace.

    \begin{theorem}[Radius-aware kernel stability]
    \label{thm:kernel-stability}
        For any $K,K'\!\in\!\mathbb S_+^n$ on the same labeled sample, with identical $\rho,C,\lambda_0$ and an unregularized intercept, $|V_\rho(K)\!-\!V_\rho(K')| \!\le\! L_\rho^{\mathrm{bal}} \|H_n(K\!-\!K')H_n\|_2$, 
        where $L_\rho^{\mathrm{bal}} = \frac{C^2}{2\lambda_0} \min\left\{ \frac{1+2\rho}{n},\frac12 \right\}$.
    \end{theorem}
    \noindent The coefficient $L_\rho^{\mathrm{bal}}$ is nondecreasing in $\rho$ and saturates at $C^2/(4\lambda_0)$. This characterizes a worst-case sensitivity bound, not monotonicity of actual classification error.

\subsection{Quantum Landmark Geometry and Ridge Bias}
\label{sec:theory-nystrom}
    Let $K_{\mathrm{Nys}} \!=\! C_XW^\dagger C_X^\top$ and $K_\gamma \!=\! C_X(W \!+\! \gamma I_m)^{-1}C_X^\top$ be the exact Nystr\"om and ridge-regularized kernels. The fidelity representation admits a geometric interpretation: the landmark operators span $\mathcal S_Z \!=\! \operatorname{span}_{\mathbb R} \{R_{z_1},\ldots,R_{z_m}\}$, with Hilbert--Schmidt orthogonal projector $P_Z$.

    \begin{lemma}[Nystr\"om ordering and ridge bias]
    \label{lem:nystrom-order}
        For exact PSD kernel blocks, $0 \!\preceq\! K_\gamma \!\preceq\! K_{\mathrm{Nys}} \!\preceq\! K_Q$. If $\mu \!>\! 0$ is the smallest positive eigenvalue of $W$, then $\|K_{\mathrm{Nys}}\!-\!K_\gamma\|_2 \!\le\! \frac{\gamma}{\mu \!+\!\gamma} \|K_{\mathrm{Nys}}\|_2$.
    \end{lemma}
    \noindent The exact Nystr\"om kernel is the Gram matrix of the projected operators $P_ZR_i$. Consequently, $K_Q-K_{\mathrm{Nys}}$ is the PSD Gram matrix of their residuals. Ridge regularization contracts each positive landmark spectral mode by $\sigma/(\sigma \!+\!\gamma)$.
    Define the centered quantum landmark residual $E_Z^{\mathrm{ctr}} \!=\! \sum_{i=1}^n \|(I\!-\!P_Z)(R_i\!-\!\bar R)\|_{\mathrm{HS}}^2$.

    \begin{proposition}[Centered landmark approximation]
    \label{prop:quantum-projection}
        The centered approximation error satisfies $\|H_n(K_Q \!-\! K_{\mathrm{Nys}}) H_n\|_2 \!\le\! E_Z^{\mathrm{ctr}}$.
        Furthermore, $E_{\mathrm{app}}^{\mathrm{ctr}} :=\|H_n(K_Q-K_\gamma)H_n\|_2 \le E_Z^{\mathrm{ctr}} +\frac{\gamma}{\mu+\gamma} \|H_nK_{\mathrm{Nys}}H_n\|_2$.
    \end{proposition}
    \noindent 
Combined with \cref{thm:kernel-stability}, the PSD ordering shows that exact Nystr\"om approximation and ridge regularization cannot decrease the optimal robust training value. This ordering need not hold under finite-shot measurements.

\subsection{Finite-Shot Kernel Perturbation}
\label{sec:theory-shots}
    Assume that each distinct nontrivial fidelity query uses $S$ independent ideal Bernoulli measurements, with symmetric reuse and exact unit diagonals. Define $\varepsilon_{S,\delta} \!=\! \sqrt{\frac{\log(2N/\delta)}{2S}}$, $c_{n,m} \!=\! \sqrt{m(n-1)}$, $w_m\!=\!\sqrt{m(m-1)}$.

    \begin{lemma}[Finite-shot concentration]
    \label{lem:shot-concentration}
        With probability at least $1-\delta$, all queried fidelities simultaneously satisfy $\max_{(x,z)\in\mathcal I} |\widehat k_Q(x,z) \!-\! k_Q(x,z)| \!\le\! \varepsilon_{S,\delta}$.
        On the same event, $\|\widehat C_X \!-\! C_X\|_F \!\le\! c_{n,m} \varepsilon_{S,\delta}$
        and the PSD-repaired landmark block satisfies $\|\overline W-W\|_2
\le \|\widehat W-W\|_F
\le w_m\varepsilon_{S,\delta}.$ 
    \end{lemma}
    \noindent Let $M_C \!=\! \|C_X\|_2$. Standard inverse and inverse-square-root perturbation bounds yield $\|\widehat K_\gamma \!-\! K_\gamma\|_2 \!\le\! E_{\mathrm{shot}}^G$ and $\|\widehat\Psi \!-\! \Psi\|_F \!\le\! E_{\mathrm{shot}}^F$, where $E_{\mathrm{shot}}^G \!=\! \frac{(2M_C+c_{n,m}\varepsilon)c_{n,m}\varepsilon} {\gamma}+ \frac{M_C^2w_m\varepsilon}{\gamma^2}$, and $E_{\mathrm{shot}}^F = \frac{c_{n,m}\varepsilon}{\sqrt{\gamma}} +\frac{\|C_X\|_Fw_m\varepsilon} {2\gamma^{3/2}}$, with $\varepsilon=\varepsilon_{S,\delta}$.

    \begin{theorem}[Finite-shot robust-value stability]
    \label{thm:shot-value}
        Under \cref{lem:shot-concentration}, with probability at least $1\!-\!\delta$, let $B_{\mathrm{Gram}} \!=\! L_\rho^{\mathrm{bal}}E_{\mathrm{shot}}^G$, $B_{\mathrm{feat}} \!=\!C\sqrt{\frac{2C}{\lambda_0}} \sqrt{a_\rho}\,E_{\mathrm{shot}}^F$, $a_\rho \!=\! \min\!\left\{\!1,\frac{1+2\rho}{n}\!\right\}$
        \begin{equation} 
        \label{eq:theory-Bshot} 
            |V_\rho(\widehat K_\gamma) \!-\! V_\rho(K_\gamma)| \!\le\! B_{\mathrm{shot}} \!:=\! \min\{B_{\mathrm{Gram}},B_{\mathrm{feat}}\}, 
        \end{equation} 
    \end{theorem}
 
The Gram route exploits radius-aware stability
(\cref{thm:kernel-stability}), while the feature route
uses hinge-loss Lipschitz continuity and the optimizer
bound $\|w\|\le\sqrt{2C/\lambda_0}$.
Both hold on the same concentration event, so their
minimum introduces no additional failure probability.


\subsection{End-to-End Robust Training-Value Guarantee}
\label{sec:theory-end-to-end}
    Let $\widehat J_\rho$ be the robust objective evaluated using $\widehat\Psi$. Suppose the returned classifier $(\widehat w,\widehat b)$ has a valid primal--dual certificate, $0 \!\le\! \widehat J_\rho(\widehat w, \widehat b) \!-\! V_\rho(\widehat K_\gamma) \!\le\! \varepsilon_{\mathrm{opt}}$.

    \begin{theorem}[End-to-end finite-shot guarantee]
    \label{thm:end-to-end}
        Conditionally on the fixed training sample, quantum encoding, and landmarks, under ideal finite-shot measurements, with probability at least $1\!-\!\delta$, then $\!-\!B_{\!\mathrm{shot}} \!\le\! \widehat J_{\rho}(\widehat w,\widehat b) \!-\! V_{\rho}(K_Q) \!\le\! \varepsilon_{\!\mathrm{opt}} \!+\! L_\rho^{\!\mathrm{bal}} E_{\mathrm{app}}^{\mathrm{ctr}} \!+\! B_{\mathrm{shot}}$.
    \end{theorem}

    Under \cref{thm:end-to-end}, the upper bound additionally satisfies $|\widehat J_{\!\rho}(\widehat w,\widehat b) \!-\! V_{\!\rho}(K_Q)| \!\le\! \epsilon_{\!\mathrm{opt}} \!+\! B_{\!\mathrm{shot}} \!+\! L_\rho^{\!\mathrm{bal}} \big[ E_Z^{\mathrm{ctr}} \!+\! \frac{\gamma}{\mu \!+\! \gamma} \|H_nK_{\mathrm{Nys}} H_n\|_2 \big]$.
    For fixed $n,m,\gamma,C,\lambda_0,\rho$, the finite-shot term satisfies $B_{\mathrm{shot}} \!=\! O(\sqrt{\log(N/\delta)/S})$. Thus, the bound separates quantum landmark geometry, ridge bias, finite-shot uncertainty, and numerical optimization error. These guarantees concern the optimal empirical robust training value; they do not establish quantum speedup or out-of-distribution generalization.

%% file: Sections/Sec5.tex
\section{Experiments}
\label{sec:experiments}

We evaluate DRQKL along three dimensions:
(i) visual recognition under controlled subpopulation
shifts relative to ERM on the same estimated quantum
kernel; (ii) effects of landmark approximation,
ridge regularization, and finite-shot measurements
on the optimal robust training value; and
(iii) quantum-kernel acquisition efficiency.
The comparison varies only the Pearson
$\chi^2$ ambiguity radius $\rho$, holding the
training samples, image representation, quantum
circuit, landmarks, finite-shot kernel realization,
and regularization fixed.


\subsection{Evaluation Setting}
\label{sec:exp-setup}

\noindent\textbf{Datasets and preprocessing.}
We evaluate four binary $28\times28$ grayscale classification
tasks: MNIST (3 vs.\ 8), Fashion-MNIST (T-shirt/top vs.\ shirt),
BreastMNIST (malignant vs.\ normal/benign), and PneumoniaMNIST
(normal vs.\ pneumonia)
\citep{lecun1998gradient,xiao2017fashion,yang2023medmnist}.
The positive classes are 8, shirt, malignant, and pneumonia,
respectively; BreastMNIST's malignant label is remapped from
0 to $+1$. MNIST and Fashion-MNIST use stratified 15\%
validation splits and official test sets, while MedMNIST
uses its official splits. We use at most $2{,}000$ stratified
training examples per task, except BreastMNIST ($n=546$).
Training-fitted standardization and PCA reduce images to
$q=6$ coordinates, followed by bounded angle rescaling.
The fixed two-layer quantum feature map is described in
\cref{sec:visualpipeline}. Exact statevector fidelities
serve as references, while finite-shot estimates use ideal
Bernoulli sampling, symmetric reuse, and exact
self-fidelities. Preprocessing and landmark selection
use training data only.

\noindent\textbf{Training and evaluation.}
Unless otherwise specified, we use $m=64$ landmarks,
$\gamma=0.02$, $S=256$ shots per fidelity query, and
$\lambda_0=1$. We vary $m\in\{16,32,64,128\}$,
$S\in\{32,64,128,256,512,1024\}$, and
$\rho\in\{0,0.1,0.25,0.5,1,2,5\}$.
The SVM penalty $C$ and positive ambiguity radius $\rho$
are selected using validation data, with $C$ fixed within
each paired comparison. Q-ERM ($\rho=0$) and DRQKL
($\rho>0$) share the PSD-stabilized Nystr\"om features
$\widehat\Psi$ and use
convex hinge-SVM and exact conic robust-SVM formulations
(\cref{eq:socp}), respectively. The quantum encoding
remains fixed. Across five paired seeds, both methods
share training samples, preprocessing, circuits,
landmarks, finite-shot kernel realizations, and
regularization. We report mean $\pm$ sample standard
deviation across seeds and compute AUROC and
worst-group accuracy differences within each
paired seed.
We solve the convex DRO formulation using the CLARABEL \cite{Goulart2026Clarabel} conic solver via CVXPY with default tolerances. Across five runs, the maximum primal--dual optimality gap and constraint feasibility residual are $1.11\times10^{-8}$ and $1.84\times10^{-16}$.

\subsection{Visual Classification under Distribution Shift}
\label{sec:exp-robustness}

\noindent\textbf{Nominal classification.}
\cref{tab:exp-nominal} compares DRQKL with linear and
Gaussian-RBF SVMs and quantum Nystr\"om ERM (Q-ERM)
across four benchmarks. DRQKL improves nominal AUROC
over matched Q-ERM by $0.002$, $0.008$, $0.011$, and
$0.009$, respectively ($0.0075$ on average).
On BreastMNIST, DRQKL achieves $0.947$ AUROC,
versus $0.936$ for Q-ERM and $0.932$ for RBF SVM.
Although RBF SVM outperforms DRQKL on the other
three tasks, the matched Q-ERM comparison shows
consistent gains from robust training within the
same quantum representation, without establishing
a quantum advantage over classical kernels.


    \begin{table*}[h]
        \centering
        \caption{ \textbf{Nominal visual classification.} AUROC (mean $\pm$ standard deviation over five seeds). Q-ERM and DRQKL share identical finite-shot Nystr\"om representations within each paired run. }
        \label{tab:exp-nominal}
        \small
        \setlength{\tabcolsep}{8pt}
        \begin{tabular}{@{}lcccc@{}}
        \toprule
            Dataset & Linear SVM & RBF SVM & Q-ERM & DRQKL \\
        \midrule
            MNIST 3/8 & $0.976\pm0.003$ & $\mathbf{0.992\pm0.003}$ & $0.982\pm0.004$ & $0.984\pm0.004$ \\ 
            Fashion-MNIST 0/6 & $0.928\pm0.007$ & $\mathbf{0.951\pm0.006}$ & $0.925\pm0.011$ & $0.933\pm0.010$ \\ 
            BreastMNIST & $0.901\pm0.016$ & $0.932\pm0.015$ & $0.936\pm0.021$ & $\mathbf{0.947\pm0.020}$ \\ 
            PneumoniaMNIST & $0.915\pm0.014$ & $\mathbf{0.921\pm0.012}$ & $0.870\pm0.018$ & $0.879\pm0.017$ \\
        \bottomrule
        \end{tabular}
    \end{table*}

\noindent\textbf{Robustness to represented mixture shifts.}
We evaluate controlled subpopulation shifts using a binary
style attribute $A\in\{0,1\}$ that selects one of two
fixed, label-preserving transformations
$\mathcal T_0,\mathcal T_1$.
Training assignments satisfy
$\Pr_{\mathrm{tr}}(A=1\mid Y=+1)=0.9$ and
$\Pr_{\mathrm{tr}}(A=1\mid Y=-1)=0.1$.
On disjoint held-out images, evaluation uses balanced
conditional assignments $(0.5,0.5)$ and reversed
assignments $(0.1,0.9)$, respectively, under the same
transformations. We report shifted AUROC and worst-group
accuracy
$\operatorname{Acc}_{\mathrm{WG}}=
\min_{(y,a)\in\mathcal G}
\Pr(\widehat y(X)=y\mid Y=y,A=a)$,
where $\mathcal G=\{-1,+1\}\times\{0,1\}$.
For a fixed classifier, pure mixture reweighting
preserves group-conditional accuracy when the
conditional distributions remain unchanged,
although aggregate discrimination may vary.

\begin{figure}[h]
        \centering
        \begin{subfigure}[t]{0.48\columnwidth}
            \centering
            \includegraphics[width=\linewidth]{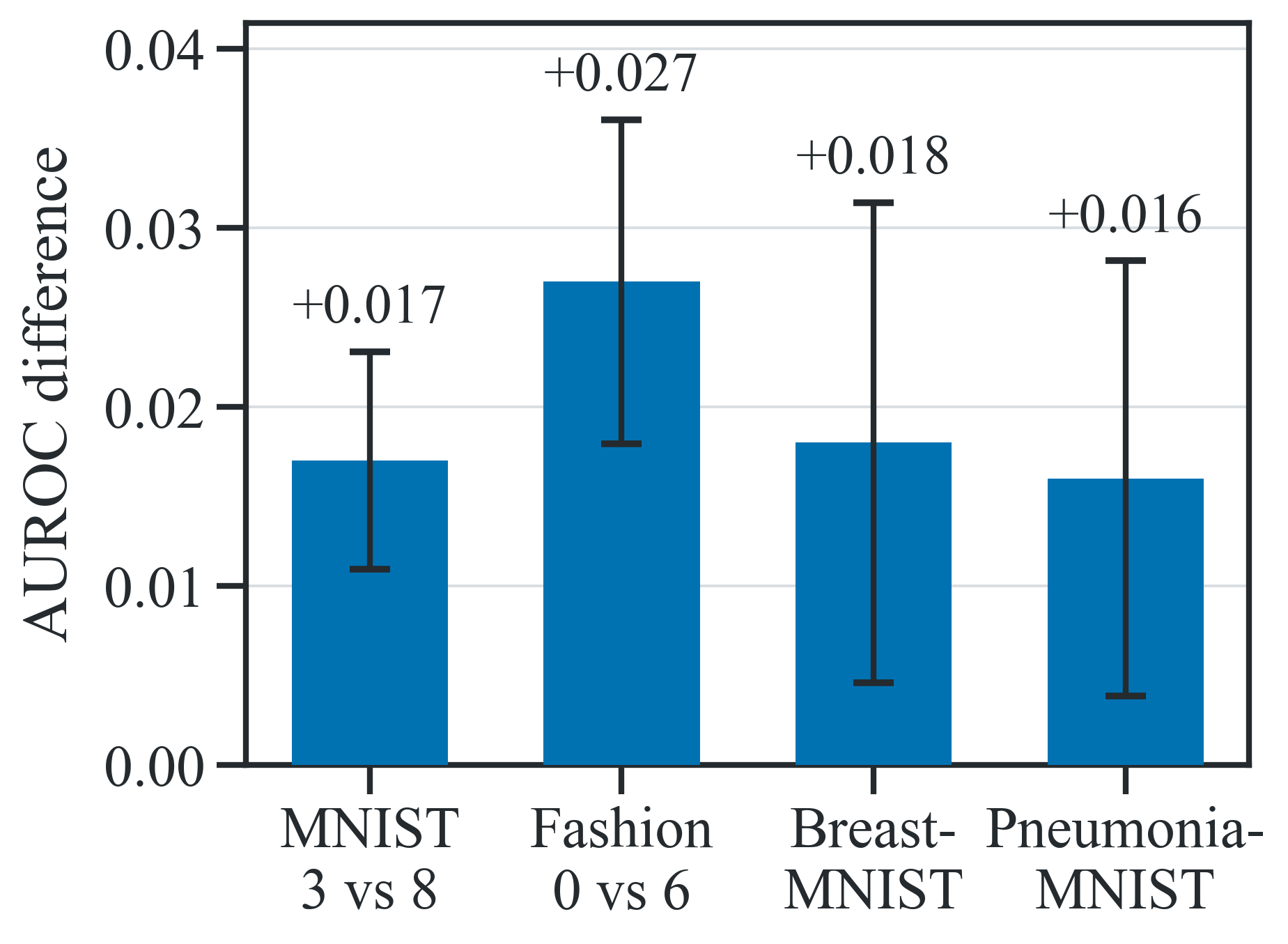}
            \caption{Shifted AUROC.}
            \label{fig:shift-auroc-gain}
        \end{subfigure}
        \hfill
        \begin{subfigure}[t]{0.48\columnwidth}
            \centering
            \includegraphics[width=\linewidth]{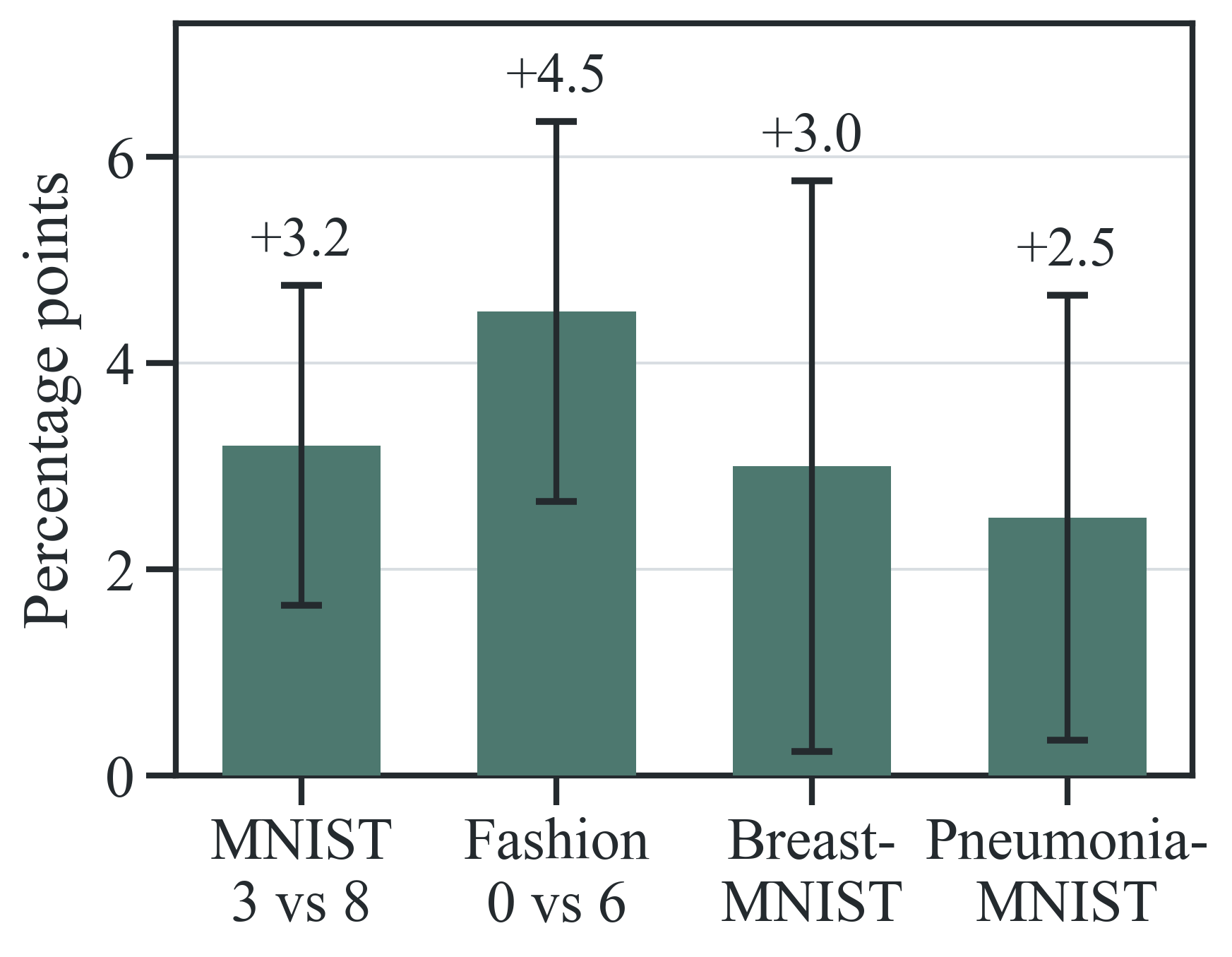}
            \caption{Worst-group accuracy.}
            \label{fig:worst-group-gain}
        \end{subfigure}
        \caption{ \textbf{Performance improvements under represented subpopulation shifts.} Mean differences between DRQKL and matched Q-ERM across four binary classification benchmarks. Positive values favor robust training.}
        \label{fig:exp-shift-gain}
    \end{figure}

\noindent\textbf{Classification under distribution shift.}
Using matched quantum-kernel measurements,
DRQKL improves shifted AUROC over Q-ERM by
$0.017$, $0.027$, $0.018$, and $0.016$ across four
benchmarks, with worst-group accuracy gains of
$3.2$, $4.5$, $3.0$, and $2.5$ percentage points
(\cref{tab:exp-shift}). 
Average gains are $0.0195$
AUROC and $3.3$ percentage points, respectively,
with the largest improvements on Fashion-MNIST.
\cref{fig:exp-shift-gain} summarizes these results
across all four benchmarks.
All mean differences favor DRQKL, although
statistical consistency requires seed-wise paired
variability. These findings concern represented
mixture shifts, not unseen transformations or
acquisition domains.

    \begin{table*}[h]
    \centering
    \caption{ \textbf{Robustness under represented mixture shifts.} Reported mean $\pm$ standard deviation over five seeds, with calculated 95\% confidence intervals shown in brackets. Intervals use the Student's $t$-distribution.}
    \label{tab:exp-shift}
    \small
    \setlength{\tabcolsep}{6pt}
    \begin{tabular}{@{}lcccc@{}}
    \toprule
        & \multicolumn{2}{c}{Shifted AUROC}
        & \multicolumn{2}{c}{Worst-group accuracy}\\
    \cmidrule(lr){2-3}
    \cmidrule(l){4-5}
        Dataset & Q-ERM & DRQKL & Q-ERM & DRQKL \\
    \midrule
        MNIST 3/8
        & \shortstack{$0.902\pm0.010$\\$[0.890,0.914]$}
        & \shortstack{$\mathbf{0.919\pm0.009}$\\$[0.908,0.930]$}
        & \shortstack{$0.730\pm0.025$\\$[0.699,0.761]$}
        & \shortstack{$\mathbf{0.762\pm0.024}$\\$[0.732,0.792]$}
        \\
        Fashion-MNIST 0/6
        & \shortstack{$0.820\pm0.015$\\$[0.801,0.839]$}
        & \shortstack{$\mathbf{0.847\pm0.013}$\\$[0.831,0.863]$}
        & \shortstack{$0.657\pm0.030$\\$[0.620,0.694]$}
        & \shortstack{$\mathbf{0.702\pm0.028}$\\$[0.667,0.737]$}
        \\
        BreastMNIST
        & \shortstack{$0.843\pm0.022$\\$[0.816,0.870]$}
        & \shortstack{$\mathbf{0.861\pm0.020}$\\$[0.836,0.886]$}
        & \shortstack{$0.621\pm0.045$\\$[0.565,0.677]$}
        & \shortstack{$\mathbf{0.651\pm0.042}$\\$[0.599,0.703]$}
        \\
        PneumoniaMNIST
        & \shortstack{$0.787\pm0.020$\\$[0.762,0.812]$}
        & \shortstack{$\mathbf{0.803\pm0.018}$\\$[0.781,0.825]$}
        & \shortstack{$0.604\pm0.035$\\$[0.561,0.647]$}
        & \shortstack{$\mathbf{0.629\pm0.033}$\\$[0.588,0.670]$}
        \\
    \bottomrule
    \end{tabular}
\end{table*}

\begin{figure}[h]
        \centering
        \includegraphics[width=0.55\columnwidth]{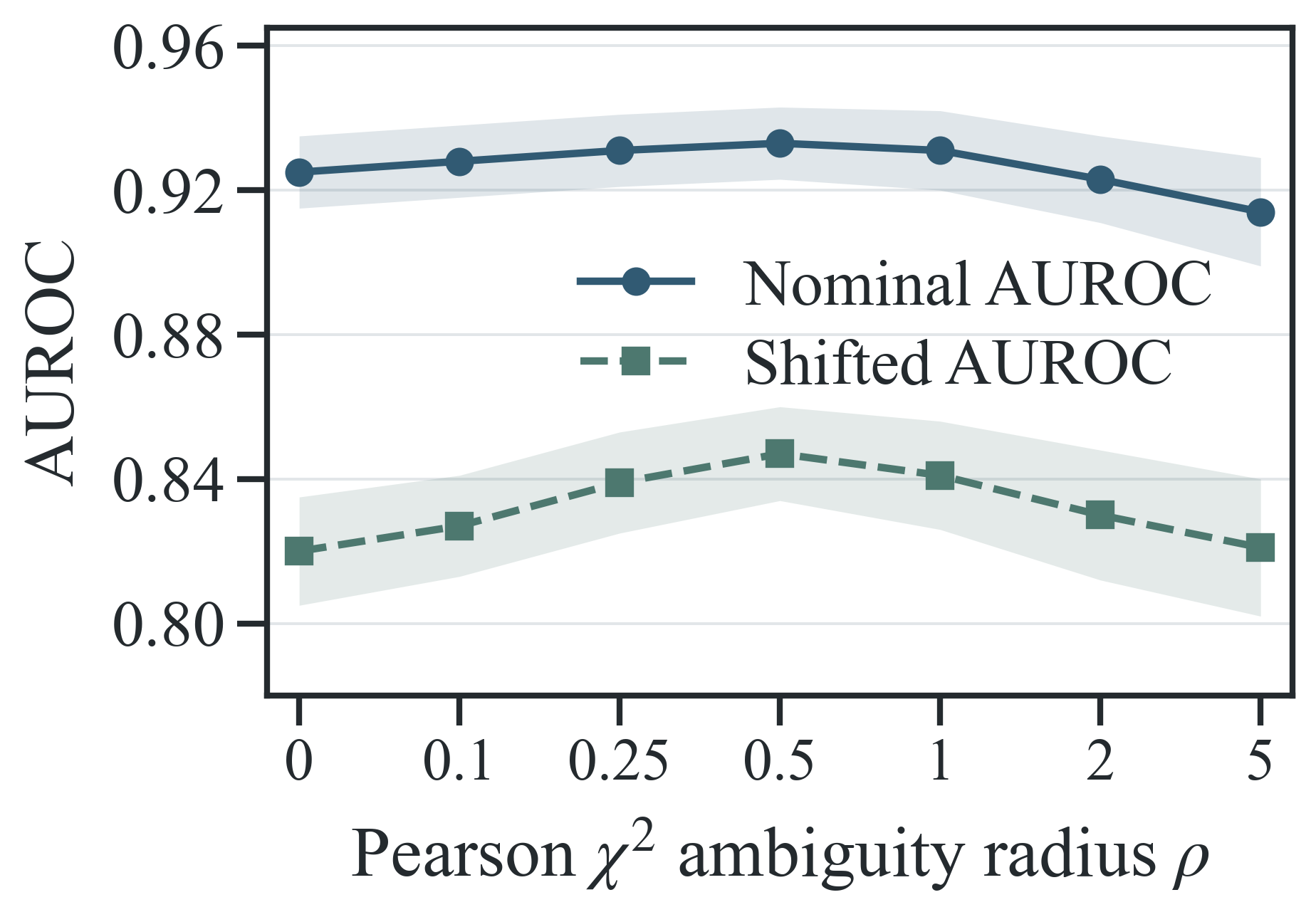}
        \caption{ \textbf{Ambiguity-radius sensitivity.} Nominal and shifted AUROC on Fashion-MNIST as functions of the Pearson $\chi^2$ radius $\rho$, with fixed quantum-kernel acquisition. }
        \label{fig:exp-rho}
    \end{figure}

\noindent\textbf{Sensitivity to the ambiguity radius.}
We vary $\rho$ while fixing the quantum representation,
landmarks, finite-shot measurements, and SVM regularization.
As shown in \cref{fig:exp-rho}, increasing $\rho$ from
$0$ to $0.5$ on Fashion-MNIST improves shifted AUROC
from $0.820$ to $0.847$ and nominal AUROC from $0.925$
to $0.933$, whereas $\rho=5$ reduces them to $0.821$
and $0.914$. Thus, moderate robustness performs best
among these settings. This nonmonotonic behavior is
consistent with \cref{thm:kernel-stability}, which bounds
robust training-value sensitivity to kernel perturbations
without implying monotonic held-out performance.
Hence, we select $\rho$ using validation data.


\subsection{Quantum-Kernel Approximation and Stability}
\label{sec:exp-theory}

\noindent\textbf{Quantum-kernel approximation.}
We compare the exact fidelity kernel $K_Q$, Nystr\"om
approximation $K_{\mathrm{Nys}}$, ridge-stabilized
kernel $K_\gamma$, and finite-shot surrogate
$\widehat K_\gamma$ to separate landmark approximation,
ridge effects, and measurement uncertainty in the
optimal robust training value. BreastMNIST ($n=546$)
permits full-Gram statevector references; the remaining
benchmarks use smaller fixed reference subsets.
Comparisons hold training data, ambiguity radius,
SVM regularization, and solver tolerances fixed.

\begin{figure}[h]
        \centering
        \includegraphics[width=0.55\columnwidth]{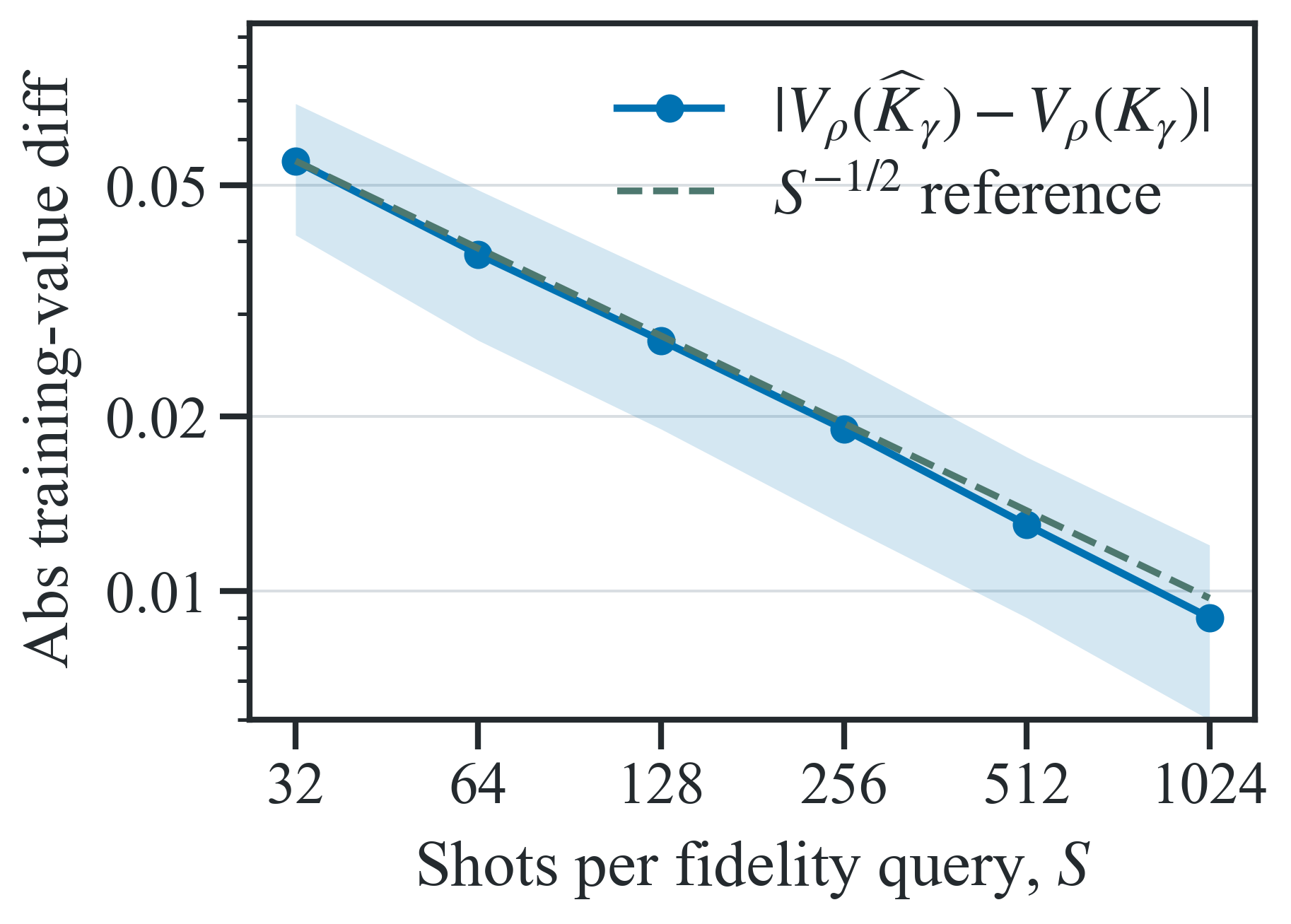}
        \caption{ \textbf{Finite-shot robust objective sensitivity.} Absolute optimal difference $|V_{\!\rho}(\widehat K_\gamma)\!-\!V_{\!\rho}(K_\gamma)|$ vs shot budget.}
        \label{fig:exp-finite-shot}
    \end{figure}

\noindent\textbf{Finite-shot objective sensitivity.}
We isolate measurement uncertainty using
$D_{\mathrm{shot}}\!=\!
|V_\rho(\widehat K_\gamma)\!-\!V_\rho(K_\gamma)|$,
varying $S$ while fixing the data, circuit,
landmarks, ridge parameter, $\rho$, and SVM
regularization. In \cref{fig:exp-finite-shot},
$D_{\mathrm{shot}}$ decreases from $0.055$ at
$S\!=\!32$ to $0.009$ at $S\!=\!1024$, an $83.6\%$
reduction with $32$ times more shots.
The endpoint-based exponent is approximately $-0.52$,
consistent with the $S^{-1/2}$ dependence in
\cref{thm:shot-value}. The theorem provides a
high-probability upper bound, not an exact rate
for measurement realizations.

\noindent\textbf{End-to-end stability.}
The guarantee in \cref{thm:end-to-end} combines
landmark approximation, ridge bias, finite-shot
uncertainty, and optimization error
into a bound on the robust training value.
It does not imply improved held-out classification
or distribution-shift generalization.
\cref{tab:exp-analytical-shot-budget} reports
concentration bounds for BreastMNIST. Increasing $S$
from $32$ to $1024$ reduces $\varepsilon_{S,\delta}$
from $0.4692$ to $0.0829$ ($82.3\%$), the cross-kernel
error bound from $87.63$ to $15.49$, and the
landmark-kernel error bound from $29.79$ to $5.27$.
These worst-case bounds follow the predicted
$\mathcal O(S^{-1/2})$ dependence but can be
conservative relative to realized kernel errors.
The reduction requires $32$ times more circuit
executions.


    \begin{table}[h]
        \centering
        \caption{ \textbf{Finite-shot concentration and quantum measurement costs.} Analytical quantities with $n\!=\!546$, $m\!=\!64$, and $\delta\!=\!0.05$. Here, $\mathcal E_C\!=\!c_{n,m}\varepsilon_{S,\delta}$ and $\mathcal E_W\!=\!w_m\varepsilon_{S,\delta}$ bound the cross- and landmark-kernel Frobenius errors. }
        \label{tab:exp-analytical-shot-budget}
        \small
        \setlength{\tabcolsep}{3pt}
        \begin{tabular}{@{}rrrrr@{}}
        \toprule
            $S$ & $Q_{\mathrm{train}}$ & $\varepsilon_{S,\delta}$ & $\mathcal E_C$ & $\mathcal E_W$ \\ 
        \midrule 
            32 & 1,051,648 & 0.4692 & 87.63 & 29.79 \\ 
            64 & 2,103,296 & 0.3318 & 61.96 & 21.07 \\ 
            128 & 4,206,592 & 0.2346 & 43.81 & 14.90 \\ 
            256 & 8,413,184 & 0.1659 & 30.98 & 10.53 \\ 
            512 & 16,826,368 & 0.1173 & 21.91 & 7.45 \\ 
            1024 & 33,652,736 & 0.0829 & 15.49 & 5.27 \\
        \bottomrule
        \end{tabular}
    \end{table}


\subsection{Quantum Measurement Efficiency}
\label{sec:exp-efficiency}


\noindent\textbf{Quantum-kernel acquisition complexity.}
With symmetric reuse and exact self-fidelities,
Nystr\"om requires
$N_{\mathrm{pair}}^{\mathrm{Nys}}\!=\!nm\!-\!m(m\!+\!1)/2$
distinct nontrivial training fidelity queries, versus
$N_{\mathrm{pair}}^{\mathrm{full}}\!=\!n(n\!-\!1)/2$
for the full kernel. At $S$ shots per query,
the total training measurement budget is
$Q_{\mathrm{train}}\!=\!S N_{\mathrm{pair}}^{\mathrm{Nys}}$
circuit executions, reducing acquisition from
$\mathcal O(n^2)$ to $\mathcal O(nm)$ for $m\!\ll\!n$.
At $m=64$ and $S=256$, Nystr\"om requires
$32{,}864$ queries for BreastMNIST ($n=546$)
and $125{,}920$ for $n=2{,}000$, reducing
full-kernel queries by $77.9\%$ and $93.7\%$,
respectively (\cref{tab:exp-resource}).
The corresponding measurement budgets are $8.41$ and
$32.24$ million circuit executions, excluding hardware overhead.
    \begin{table}[h]
        \centering
        \caption{ \textbf{Quantum-kernel acquisition efficiency.}}
        \label{tab:exp-resource}
        \small
        \setlength{\tabcolsep}{3pt}
        \begin{tabular}{@{}rrrrr@{}}
        \toprule
            $n$ & $m$ & Queries & Shots & Reduction\\
        \midrule
            546 & 32 & 16,944 & 4.34M & 88.6\%\\
            546 & 64 & 32,864 & 8.41M & 77.9\%\\
            546 & 128 & 61,632 & 15.78M & 58.6\%\\
        \midrule
            2,000 & 32 & 63,472 & 16.25M & 96.8\%\\
            2,000 & 64 & 125,920 & 32.24M & 93.7\%\\
            2,000 & 128 & 247,744 & 63.42M & 87.6\%\\
        \bottomrule
        \end{tabular}
    \end{table}
    
\noindent\textbf{Kernel reuse and resource accounting.}
For fixed quantum representation, landmarks,
and shot allocation, the measured kernel is
reused across ambiguity radii without additional
training fidelity queries. Each test example requires
at most $mS_{\mathrm{test}}$ circuit executions.
Reported costs exclude validation and test
acquisition, repeated runs, landmark selection,
circuit overhead, and classical optimization.
Thus, the savings concern fidelity-query
efficiency, not end-to-end computational
or quantum advantage.

%% file: Sections/Sec6.tex
\section{Conclusion}
\label{sec:conclusion}

We developed DRQKL, 
combining Pearson $\chi^2$-robust optimization
with finite-shot Nystr\"om quantum kernels for visual
classification. We establish radius-aware kernel stability
and high-probability training-value guarantees separating
landmark approximation, ridge bias, measurement uncertainty,
and optimization error. Across four benchmarks, DRQKL
improves shifted AUROC by $0.0195$ and worst-group accuracy
by $3.3$ percentage points on average over matched quantum
ERM. Nystr\"om reduces training fidelity queries by $93.7\%$
for $n=2000$ and $m=64$. These findings concern represented
distribution shifts and measurement efficiency, without
establishing generalization to arbitrary shifts or quantum
advantage. Future work will address hardware noise and
adaptive shot allocation.